\documentclass[letterpaper]{article} 
\usepackage{aaai2027}  
\usepackage[hyphens]{url}  
\usepackage{graphicx} 
\usepackage{natbib}  
\usepackage{caption} 
\usepackage{algorithm}
\usepackage{algorithmic}
\usepackage{amsmath}

\usepackage{newfloat}
\usepackage{listings}
\DeclareCaptionStyle{ruled}{labelfont=normalfont,labelsep=colon,strut=off} 
\floatstyle{ruled}
\newfloat{listing}{tb}{lst}{}
\floatname{listing}{Listing}

\usepackage{booktabs}
\usepackage{xcolor}
\usepackage{colortbl}
\usepackage{array}
\usepackage{caption}
\usepackage{graphicx}

\newcommand{\field}[1]{\texttt{#1}}
\newcommand{\embed}{Embed}
\newcommand{\struct}{Structured}
\newcommand{\single}{Single}
\newcommand{\multi}{Multiple}
\newcommand{\D}{.\allowbreak}
\newcommand{\U}{\_\allowbreak}

\title{Hybrid Search on Metadata and Text with Thresholds for Agentic Memory Stores}
\author{
    Anna Bertiger,
    Beth Bell,
    Bobby Filar
}
\affiliations{
    Sublime Security\\
    \texttt{\{anna.b, beth, bobby\}@sublimesecurity.com}
}

\title{Threshold-able Hybrid Search on Metadata and Text with Applications to Agentic Memory Stores in Security}

\begin{document}

\maketitle

\begin{abstract}
Agentic memory has become a useful tool in many agentic applications. We argue for the particular importance of agentic memory where not recalling a memory if there is no relevant memory available, especially in the cyber security setting. We propose such a system designed with defensive cyber applications in mind, that explicitly allows a combination of structured and unstructured data. In particular, we propose a notion of similarity that causes items that share rare structured data and those that share similar text to be more similar. These similarities can be compared against a chosen threshold, which determines whether the system retrieves the most similar available item or abstains from retrieval, which avoids passing insufficiently relevant information to the agent. We compare this to a baseline of an embedding of the structured data concatenated with an embedding of unstructured data, and show the usefulness of our system on labeled email campaign data and on a live agentic security system designed to analyze potentially malicious email. 
\end{abstract}

\section{Introduction}
Agentic memory has been shown to be a key way to improve agents and avoid issues of catastrophic forgetting. Often, this is powered by some kind of information retrieval system that retrieves relevant memories. In many cases, these need some kind of hybrid search through different factors, mixing a combination of structured and unstructured data. This is perhaps especially true in security applications. Emails come with structured data, such as sender domains, and unstructured data, such as body or subject text. Command lines come with the user running them and their permissions and the actual command line. A self learning agentic classifier for this data needs to account for both the structured and unstructured data in order to build an effective memory system. 

One classical solution is hybrid search, searching on the structured data and the unstructured data and then using a re-ranker to build one list of results. But this solution does not allow us to ``pass" when no search result is relevant, since standard hybrid search does not create a score consistent across different rankings with which to provide a cut off. 

In many cases, one might have an already quite accurate agentic system that needs local personalization, in addition to occasional global corrections. Injecting unnecessary lessons can be harmful to the system, increasing costs, creating confusion, and causing context rot, so just injecting the top $k$ results of a re-ranker need not solve RAG on hybrid data. 

Thus, we search for a method of blending the results of structured and unstructured search data that allows for a relevance score that is comparable across different searches and data sources. We propose using idf, rather than the more traditional tf-idf for the structured data, and an embedding strategy for the unstructured data. Cosine similarity and idf compare well in that they can be forced on to the same scales, thus we can combine them with a score on a single scale that is comparable. In addition, the original use for tf-idf doesn't apply, since the structured data is not of arbitrary length. 

We present a general retrieval system which we believe will be particularly useful in security, in part because it focuses on rare elements that match across structured items, which corresponds to potential Indicators of Compromise. For this paper, we will focus on the application of an agentic system for determining whether an email is malicious, though we note that this method should work for agentic memory for other kinds of systems that need to use both structured and unstructured data, particularly those systems where rare structured data matters more than common structured data which are not uncommon in security. 

\section{Retrieval Algorithm}
The similarity between two items $i$ and $j$ is given by 
\begin{align}
s(i,j) ={}& -\ln\!\left(1-\frac{e_i\cdot e_j+1}{2}\right) \nonumber\\
          &- \sum_{f\in\mathcal{F}} \ln\frac{n_f}{N}\;
             \delta\!\left[m_i^{(f)} = m_j^{(f)}\right], \label{eq:similarity-equation}
\end{align}
where $e_i$ and $e_j$ are text embeddings of the unstructured data in the items, $m_i^{(f)}$ is the value of feature $f$ for item $i$, $n_f$ is the number of items with feature $f$, $N$ is the size of the global population and $\delta$ is an indicator function that is $1$ if the statement is true and $0$ otherwise. This formula takes the unrelated notions of similarity and puts them on the same scale of $[0,1]$, where $0$ is more similar, and then sums their logs, with a sign change to ensure that the result is positive, with larger numbers representing more similarity. In a retrieval system, more similar items should be retrieved more, and it is possible to establish a threshold for minimum required similarity for any retrieval. 

The inspiration, though not direct application, is the notion of $p$-value combination from statistics, see \cite{heard2018pvalues} for a survey of relevant methods. This transformation has the advantage of up weighting rare indicators, and not valuing common indicators particularly much at all. The security intuition is that common indicators being shared don't tell us as much, and are less likely to be indicators of compromise than rarer indicators. The fact that the email came from \texttt{gmail.com} is of much less information than the fact that it came from \texttt{rare-evil.com}. 

For practical purposes, in our email security application, we truncate both the global prevalence and the global population to $5,000$. In this context, rare elements are more likely to be a malicious indicator, but moderately uncommon ones are not likely to be malicious, or indicate particular similarity of any kind. In the email security application that we will focus on, we embed the sender display name, subject and email body (truncated for the context window), and use as structured features those features shown in Table \ref{tab:field-usage}. 

\section{Background and Related Work}

\subsection{RAG and Agentic Memory}
Retrieval-augmented generation (RAG) enables rapid adaptation by improving model behavior through the retrieval of external context during inference, rather than relying solely on model weights. This methodology is particularly beneficial in cybersecurity, where adversarial environments prevail. Defensive platforms must address a constantly evolving array of attack patterns and local analyst feedback, which complicates efforts to keep training cycles up to date.

Agentic memory systems build upon this concept by storing past errors, feedback, and corrections as reusable lessons or memories. Prior research, such as Reflexion \cite{shinn2023reflexion}, MemPrompt \cite{madaan2022memprompt}, Learning to Repair \cite{tandon2022learning}, and MemoryBank \cite{zhong2024memorybank}, demonstrates this broader approach: systems iteratively refine future behavior through structured lesson retrieval instead of model weight updates. Within this framework, an effective lesson should both clarify the reasons for message misclassifications and improve the agent’s subsequent performance. This functionality enables the capture of analyst corrections and their retrieval for structurally and semantically similar messages.

Evaluation of an agentic memory system should focus on whether corrections are retained and effectively applied to future cases. A lesson derived from one case should improve performance on a second, meaningfully similar message that was not available during the initial lesson creation. In security, classification tasks diverge from traditional RAG applications. Conventional systems typically assume that most retrieved context will support decision-making and, therefore, optimize for ranking the top-k passages. In contrast, security classification scenarios often require abstention, as there may not be relevant lessons in every instance. Returning a top-k result in such cases may reduce efficacy and introduce regressions. As a result, a memory system should implement an absolute relevance threshold rather than relying exclusively on relative ranking.

\subsection{Personalization of AI to Local Environments} 

In addition to agentic memory being useful as a means to keep an agent current, particularly for use in security, it is also critical in personalizing agents for the local context, as summarized in \cite{xu2026toward} and \cite{du2026memory}, for example. As with model freshness, this is also especially critical in the security context. For example, an enterprise that deals with a lot of very small concerns as service providers may often need to pay invoices received from a free mail account, while such a thing would be incredibly suspicious at a concern that only deals with very large enterprises. Or, an enterprise that uses psexec to distribute updates finds the use of this tool, that is also known to be used to distribute ransomware, much less suspicious than one that does not. This means that agents need local context in order to make good security decisions. 

Collectively, these lines of research indicate that the application of lesson-augmented methods in cybersecurity requires an evaluation strategy that spans three vectors: retrieval quality, persistence of quality feedback, and abstention under uncertainty. Thus, the main retrieval challenge is both ranking candidate lessons and deciding if a lesson is similar enough to act upon.

\subsection{Evaluation of Memory Systems}

The evaluation literature for RAG and memory-based systems emphasizes a limited set of metrics. Traditional information retrieval evaluations assess retrievers using metrics such as \textit{Precision@k}, \textit{Recall@k}, \textit{Mean Reciprocal Rank}, and \textit{NDCG@k}, which quantify the frequency with which relevant documents appear near the top of ranked lists. These metrics are widely used in the BEIR \cite{thakur2021beir} and TREC \cite{voorhees2005trec} benchmarks. RAGAS \cite{es2024ragas} extends this by evaluating RAG outputs with context recall and context relevance, which assess whether the retrieved context provides the material necessary to support the final output. Self-RAG \cite{asai2024selfrag} separates retrieval and generation, comparing live retrieval against an oracle to determine whether failures arise from a missing or improperly used context. ARES \cite{saadfalcon2024ares} addresses scalability by employing a large language model as a judge, validated against the output of human annotators, to evaluate context quality. Memory-based approaches such as MemPrompt, Reflexion, and MemoryBank introduce persistence-based metrics to determine whether feedback enhances performance on future related samples, whether stored lessons generalize beyond the original task, and whether retrieval becomes biased toward newer lessons due to recency rather than semantically similar memories. Historically, evaluations of memory systems have also relied on large quantities of relevant labeled data, with repeated similar agent mistakes available. This is also often missing in the security context so we apply the method introduced in \cite{luthra2026evaluating} to evaluate an agentic security system with minimal labeled data.

\section{Validation for the Email Application}

We validate our retrieval method for the email application on which we focus in two ways. Firstly, we use a curated dataset of malicious email campaigns identified by experts, and a random set of emails, and compare similarity between pairs of emails in the same campaign and random pairs of emails. Secondly, we validate the entire end to end agentic memory system for email classification, using the method for systems with limited data outlined in \cite{luthra2026evaluating}. For this test, we use real data since we need a larger context for the agentic system and more nuanced data than could easily be simulated, which we must keep private for compliance reasons. 

\subsection{Known Campaign Data} 
To test our notion of similarity, we gathered a sample of messages in known campaigns, as determined by human analysts, and a number of randomly chosen messages. All messages were shared with us by customers in order to improve our ability to detect malicious behavior. In order to provide greater transparency, for purposes of this paper, we created simulated versions of the relevant part of these messages, which we will eventually be able to share publicly.

We used the total number of distinct emails within each of 7 campaigns or a sample of 50, whichever was smaller. We included a set of 200 randomly chosen emails for comparison across a total of 8 groups. Structured data and PII were replaced by:
\begin{enumerate}
\item{Programmatically match structured-data with values and replace brand names in the text and structured fields.}
\item{Have the model read each message's text fields and return the exact strings that identify a person address, organization, or other PII.}
\item{Instruct the model to invent replacements and use code to pool the distinct strings between all campaigns and the random group so that each gets one replacement. The result is keyed by the normalized real string, so the same real value gets the same replacement everywhere.}
\item{Programmatically replace each span by an exact string match. The rest of the text remains untouched.}
\item{A final leak check looks for any real domain, local part, brand or detected string still in the output.}
\end{enumerate}

For comparison, we also tested the methodology outlined in \cite{yousuf2026utilizing}, one of very few methodologies available with a natural notion of a retrieval threshold, against this dataset. To use this methodology, we assembled the structured fields into JSON, embedded the JSON, and concatenated it with the free-text embedding, using \texttt{BAAI/bge-large-en-v1.5} \cite{bge_embedding} for both. Cosine similarity then allows us to compare the query embeddings to the lesson embeddings, given the exact same choice of emails for queries and lessons as in the above experiment. Table~\ref{tab:field-usage} shows the fields used for retrieval by both methods.

\begin{table*}[t]
\centering
\small
\setlength{\tabcolsep}{1mm}
\begin{tabular}{|>{\raggedright\arraybackslash}p{0.50\textwidth}|>{\raggedright\arraybackslash}p{0.20\textwidth}|>{\raggedright\arraybackslash}p{0.20\textwidth}|}
\hline
\textbf{Field} & \textbf{Used for} & \textbf{Values} \\
\hline
\field{sender\D display\U name} & \embed & \single \\ \hline
\field{subject\D subject} & \embed & \single \\ \hline
\field{body\D plain\D raw} & \embed & \single \\ \hline
\field{body\D links\D display\U text} & \embed & \multi \\ \hline
\field{sender\D email\D domain\D root\U domain} & \struct & \single \\ \hline
\field{sender\D email\D local\U part} & \struct & \single \\ \hline
\field{body\D links\D href\U url\D domain\D root\U domain} & \struct & \multi \\ \hline
\field{headers\D reply\U to\D email\D domain\D root\U domain} & \struct & \multi \\ \hline
\field{headers\D reply\U to\D email\D local\U part} & \struct & \multi \\ \hline
\field{headers\D domains\D domain\D root\U domain} & \struct & \multi \\ \hline
\field{attachments\D file\U extension} & \struct & \multi \\ \hline
\end{tabular}
\caption{Field Usage Reference}
\label{tab:field-usage}
\end{table*}

In our hybrid methodology, the text fields were concatenated into a single string, then embedded using \textit{BAAI/bge-large-en-v1.5} \cite{bge_embedding}, and the similarities were computed using equation \eqref{eq:similarity-equation}. 

\begin{figure*}[!t]
  \centering
  \includegraphics[width=0.8\textwidth]{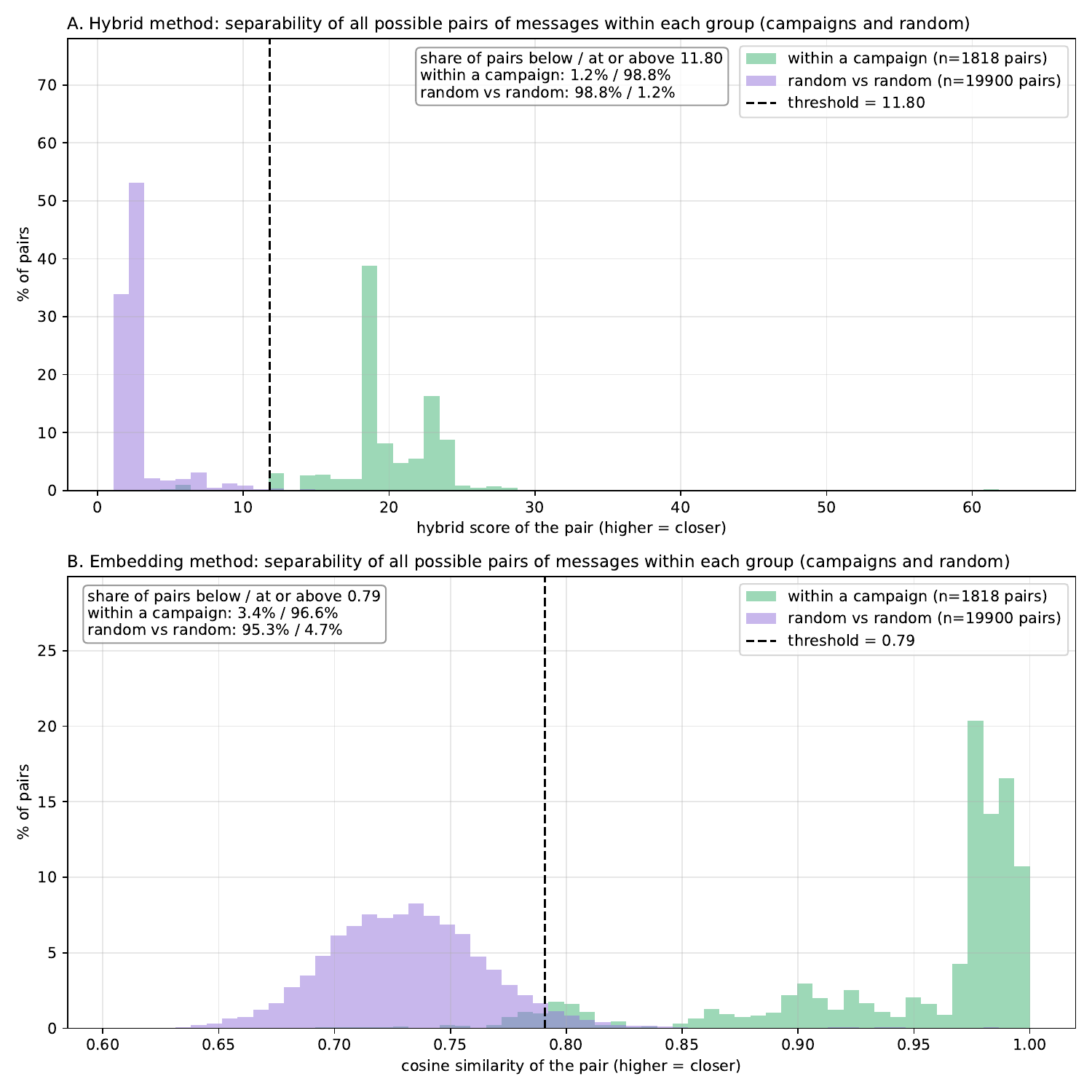}
  \caption{Hybrid retrieval on synthetic data: similarities and metrics.}
  \label{fig:full-message-comparisons-pairwise-synthetic-2026-11-03}
\end{figure*}

We performed two sets of experiments to compare our hybrid approach to the embeddings-based approach. First, we sought to determine for which of these methods two messages within the same campaign appeared more similar than two random messages. If the similarities of the two kinds of pairs are clearly separable, the similarity measure is appropriate for retrieval. If those distributions overlap, no threshold would differentiate them. We computed similarities with each method between every pair within each campaign and every random pair and found the threshold that separates them the best for each method. Our hybrid approach does a better job at separating intra-campaign pairs than the embedding-based approach. The results are shown in Figure \ref{fig:full-message-comparisons-pairwise-synthetic-2026-11-03}. 

For the second experiment, we performed an IR-style experiment to further test retrieval. Our hypothesis was that when one message from each campaign was treated as a lesson and the other messages were treated as queries, our hybrid retrieval method would always match the query to the lesson from the same campaign, and not lessons from other groups. Conversely, if random messages were treated as queries, no similarity would reach the threshold for retrieval and therefore would not result in a match with any lesson. Again, we tested this against the embeddings-based approach.

We split the campaign data into lessons and queries, with one lesson being selected from each synthetic campaign, and the remainder, plus random synthetic messages, treated as queries. We looped through the synthetic campaign emails and chose each message as the lesson for one pass, so that the choice of a particular lesson only would not bias the results. The remaining synthetic emails were treated as queries against all 7 lessons. A query from one campaign that retrieved the lesson from the same campaign was treated as correct, and one that retrieved a lesson from a different campaign or nothing at all was treated as incorrect. For random queries, if no lesson was retrieved, it was treated as correct, and if any lesson was retrieved at all, it was treated as incorrect.

\begin{figure*}[!t]
  \centering
  \includegraphics[width=0.8\textwidth]{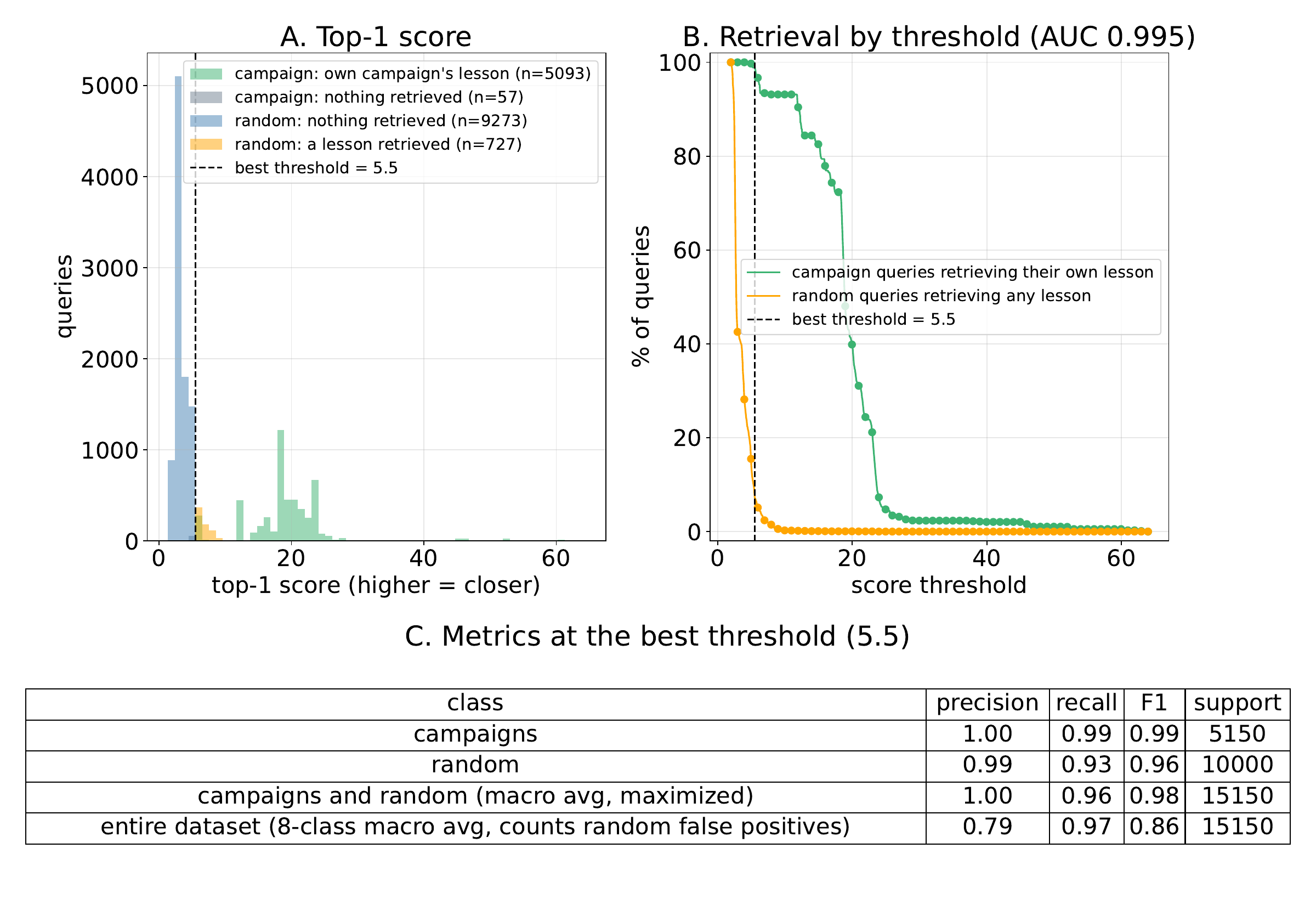}
  \caption{Embedding-based retrieval on synthetic data: similarities and metrics.}
  \label{fig:pseudonymized-lesson-mdms-retrieval-eval-2026-11-03}
\end{figure*}

Figure \ref{fig:pseudonymized-lesson-mdms-retrieval-eval-2026-11-03} shows the results of this experiment. We calculated metrics at various values of the threshold, and selected the optimal threshold by maximizing the macro-f1 of combined campaign and random groups. Panel A shows the distribution of the similarities for the campaign queries and random queries, along with the optimal threshold.  Note that no campaign queries retrieved the lesson from a different campaign. Panel B shows the proportion correct for various threshold values. Panel C shows the metrics for the combined campaigns, the random group, and averaged across them for the best threshold. The $F1$ in the third row is the average of the combined campaign and random $F1$ scores. It is the number the threshold is chosen to maximize. The last row includes the averages of metrics over the 8 individual classes (the 7 campaigns plus "random").  

\begin{figure*}[!t]
  \centering
  \includegraphics[width=0.8\textwidth]{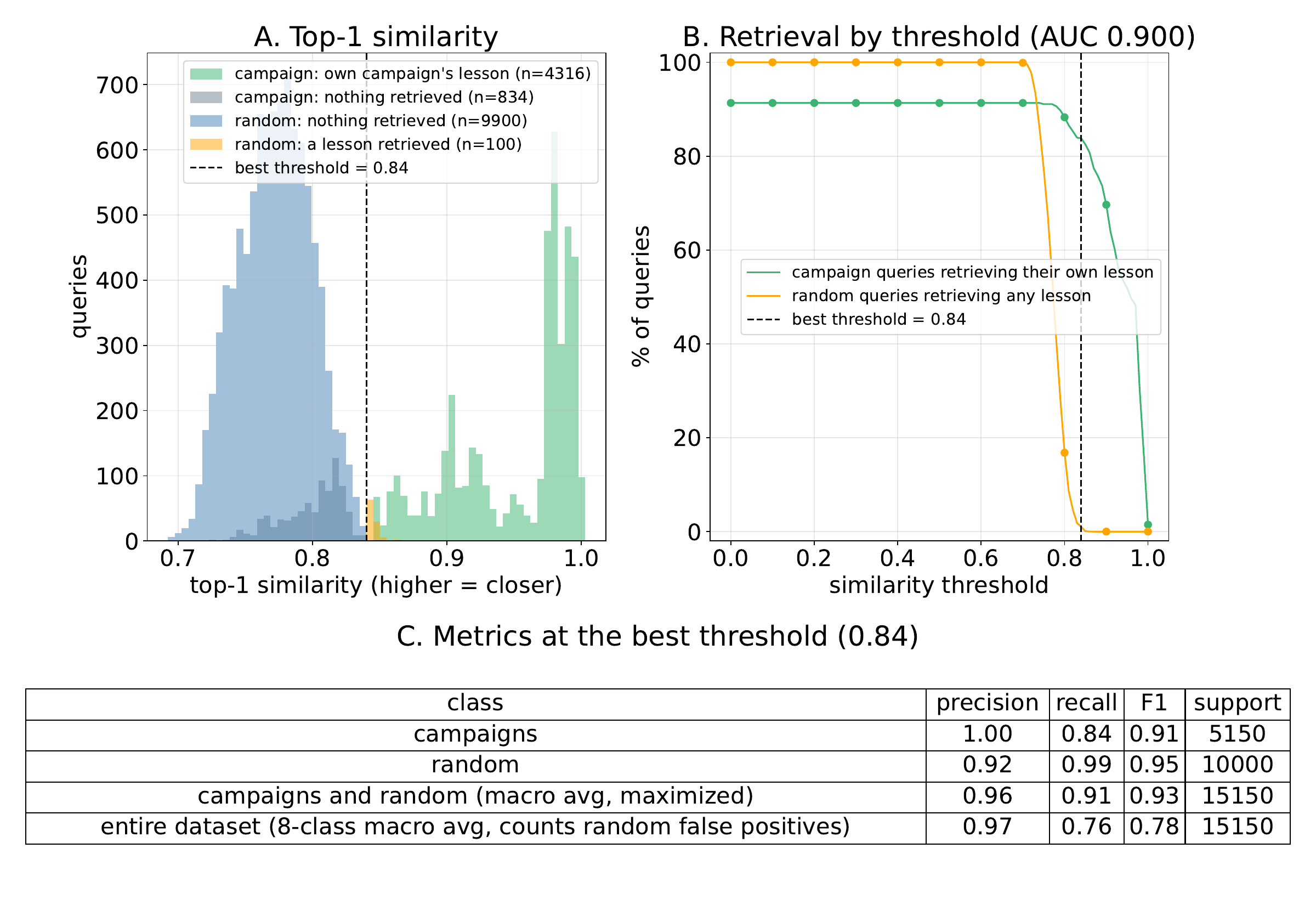}
  \caption{Embedding-based retrieval on synthetic data: similarities and metrics.}
  \label{fig:pseudonymized-lesson-mdms-alternate-retrieval-eval-2026-11-03}
\end{figure*}

Both methods perform well, but our hybrid search outperforms the embeddings-based approach when compared on the AUC and on the macro-$F_1$ for combined campaign and random groups. Note that in addition to out performing the purely embedding based method, our hybrid method also involves computing half as many embeddings for a potential compute savings.

\subsection{Agentic System End to End Test}

\begin{figure*}[!t]
  \centering
  \includegraphics[width=0.8\textwidth]{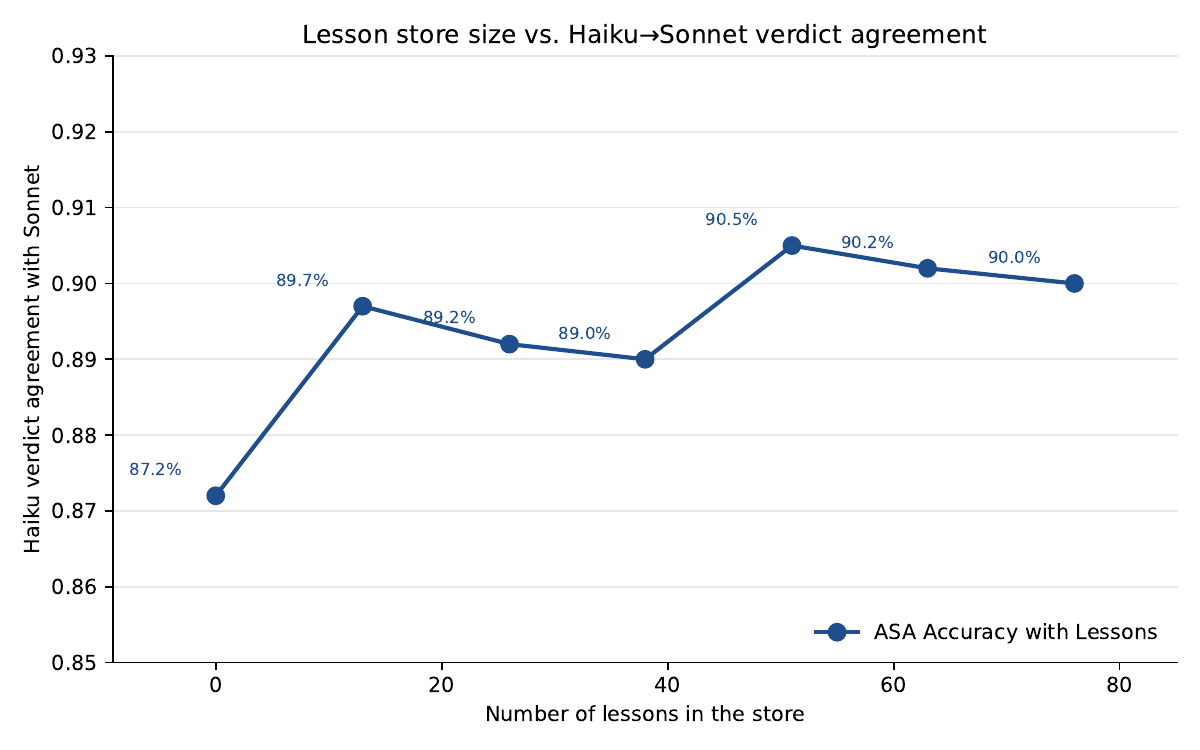}
  \caption{ASA verdict agreement with Sonnet as the lesson store grows (zoomed).}
  \label{fig:lessons-vs-accuracy-zoomed}
\end{figure*}

In addition to testing the similarity and retrieval method in isolation, we test our retrieval method as par of an end to end agentic system, using the method outlined in \cite{luthra2026evaluating}. This paper lays out a plan for evaluating an agentic learning harness with limited or no labeled data, as is so often the case in security, by leveraging the scaling hypothesis. The idea is that if a relatively smaller model can improve with the learning harness creating sparse memories relative to a larger teacher, the harness will work with a frontier model and sparse memories prompted by human feedback. 

In this case, we use an agent created to analyze email messages for malicious content named ASA, short for Automated Security Analyst. For purposes of this paper, we use ASA with two different LLMs, Claude Sonnet as a teacher and Claude Haiku as student. The memory retrieval mechanism is the one described in this paper, with a threshold imposed so that messages from the same campaign are likely to be retrieved, as described above, and that spurious messages are not likely to be retrieved. In addition, ASA has access to tools and a knowledge base designed to aid in analyzing email for security purposes. 

The increases in ASA accuracy using Haiku grow with the number of lessons learned from observing errors relative to the Sonnet teacher, suggesting that this memory retrieval method as part of the agentic harness is of value to the agent, as shown in Figure \ref{fig:lessons-vs-accuracy-zoomed}. Note also that the small dip in accuracy when some additional memories are added further emphasizes the importance of not injecting spurious memories by using only a top $k$ type metric.

\section{Conclusions and Future Work}
We see great promise in memory augmented agentic systems for security, but in this work, we see the need for specialized systems that are engineered around a blend of fundamental security and AI understanding. In addition to the usefulness of this similarity measurement for an agentic memory system that we have illustrated here, we also see promise in a number of other applications, including automatic campaign detection and more traditional machine learning applications.

\bibliography{references}

\end{document}